\documentclass[11pt,a4paper]{isoplex-report}

\newcommand{\doi}[1]{doi: \href{https://doi.org/#1}{\nolinkurl{#1}}}

\title{Macro, a virtual cell model\\for predicting perturbation responses\\across cellular contexts}

\reportauthors{Youcheng~Li\textsuperscript{1,2},
  Zijie~Liu\textsuperscript{2},
  Guandu~Wu\textsuperscript{2},
  Teng~Wang\textsuperscript{2},\\
  Zhenchao~Tang\textsuperscript{3},
  Flavio~Salazar-Onfray\textsuperscript{4},
  Cheng~Zhang\textsuperscript{5},
  Adnane~Achour\textsuperscript{6},\\
  Binbin~Su\textsuperscript{2,*},
  Volker~M.~Lauschke\textsuperscript{6,*},
  Xuexin~Li\textsuperscript{7,6,*},
  Liwei~Wang\textsuperscript{1,*}}
\reportinstitutions{%
  \textsuperscript{1}Peking University\quad
  \textsuperscript{2}Isoplex Labs\quad
  \textsuperscript{3}Sun Yat-sen University\quad
  \textsuperscript{4}University of Chile\quad
  \textsuperscript{5}King's College London\quad
  \textsuperscript{6}Karolinska Institutet\quad
  \textsuperscript{7}The Fourth Affiliated Hospital of China Medical University\par
  \textsuperscript{*}Corresponding authors}
\date{\today}
\reportid{TR-2026-002}
\reportversion{0.19}
\reportshorttitle{Macro}
\reportkeywords{gene knockdown, Perturb-seq, cross-cell-line prediction, perturbation discrimination, Macro}

\begin{document}
\maketitle
\hypersetup{pdftitle={Macro, a virtual cell model for predicting perturbation responses across cellular contexts},pdfauthor={Youcheng Li, Zijie Liu, Guandu Wu, Teng Wang, Zhenchao Tang, Flavio Salazar-Onfray, Cheng Zhang, Adnane Achour, Binbin Su, Volker M. Lauschke, Xuexin Li, Liwei Wang}}

\begin{abstract}\small
A gene knockdown can leave a recognizable transcriptional signature across cell lines even when different downstream genes respond. Predicting which of these changes will persist in a new cellular context is a central challenge for virtual cells. We developed \textbf{Macro}, a virtual cell model that combines measured responses to the same perturbation in other cell lines with gene-level predictions informed by the recipient cell line's basal expression profile. A separate step calibrates response magnitude. We evaluated Macro using seven screens comprising approximately 10.68 million cells across six human cell lines. On 1,357 Jurkat targets, the gap in perturbation discrimination between models trained on HCT116 alone and on five cell lines \textbf{narrowed by 93\% when both had access to the same prior measurements}. Across 310 knockdowns in Jurkat and K562, 47,681 target--readout gene pairs reached the effect threshold in at least one line. \textbf{Of these, 86.4\% reached it in only one line}, whereas 0.26\% reached it in both lines with opposite signs. Across four equally weighted held-out cell lines, Macro ranked first among nine methods in direction fidelity, significant-gene reach and normalized mean absolute error. On 121 HepG2 targets, multi-source Macro achieved higher direction fidelity than direct transfer from K562 (0.6163 versus 0.3884) but lower perturbation discrimination. In a separate comparison with the measured response fixed for each target, amplitude calibration improved the composite score. Adding the learned prediction under matched calibration yielded no clear additional gain. Distinguishing perturbation identity from downstream effects may help prioritize which responses to verify in disease-relevant cells when evaluating therapeutic targets.
\end{abstract}

\section{Introduction}
\label{sec:introduction}

The consequences of a gene knockdown can depend on the cell in which it occurs. For example, knockdown of \textit{EXOSC2} increased \textit{SNHG3} expression in both Jurkat and K562 cells. After \textit{URB1} knockdown, \textit{MTA2} expression rose in Jurkat but changed little in K562. After \textit{FBL} knockdown, even the direction of the response differed. Expression of \textit{HIST1H1C} rose in Jurkat and fell in K562 (Fig.~\ref{fig:recovery}b). For a virtual cell, the challenge is to anticipate which of these patterns will emerge when only one side of the comparison has been measured. \textbf{Given a measured response in one cell line, which downstream changes will persist, weaken or reverse in another?}

\newpage
A virtual cell could help researchers choose which interventions to test, from experiments that probe gene function to studies that evaluate therapeutic targets~\citep{bunne2024virtualcell}. Genome-scale Perturb-seq now measures the transcriptional effects of thousands of genetic perturbations at single-cell resolution~\citep{replogle2022}. As perturbation atlases expand across cell lines, it becomes possible to compare responses to the same knockdown in different cellular environments~\citep{nadig2025}. Even large screens, however, cover only a fraction of the possible combinations of perturbations and cell states. The practical question is how to use the combinations already measured to predict those still missing.

One approach is to learn how genes, perturbations and cellular states relate to one another. GEARS uses relationships between genes to predict transcriptional responses~\citep{roohani2024gears}. Single-cell foundation models such as scGPT learn representations of cells and genes from large expression datasets~\citep{cui2024scgpt}, and methods such as STATE aim to predict responses across experimental contexts~\citep{adduri2026state}. In independent benchmarks, however, complex predictors have struggled to outperform simple statistical baselines~\citep{ahlmann2025}. Interpreting these comparisons requires knowing which measurements each predictor can use.

A single screen can inform a prediction in two ways. During training, the model can learn from the responses to many different perturbations. At prediction time, the model may also have access to a measurement of the same knockdown in another cell line~\citep{zhu2026transcouter}. Transferring that measured response directly provides a starting prediction against which to assess the contribution of the learned model. If the target has never been screened, responses to related knockdowns offer a different reference.

The value of either reference depends on what the prediction must accomplish. A predicted expression profile may distinguish the correct knockdown from hundreds of alternatives yet give the wrong direction of change for an individual downstream gene. A therapeutic hypothesis may depend on the direction of that very change. \textbf{Identifying a perturbation and predicting its downstream effects are distinct tests of a virtual cell.} Scoring these abilities separately reveals where a recognizable signature masks a biologically important difference.

We developed \textbf{Macro} to examine what each source of information contributes to cross-context prediction. Macro uses measured responses to the same perturbation as an empirical prior. It combines this prior with gene-level predictions based on the recipient cell line's basal expression profile and the molecular features of the target. A separate step calibrates response magnitude. Holding the measured profile and scoring conditions fixed allows us to compare the contribution of adding a learned response with that of rescaling the prediction.

We evaluated Macro across seven screens of approximately 10.68 million cells from six human cell lines. Across four held-out lines, Macro had the highest mean direction fidelity and significant-gene reach and the lowest normalized mean absolute error among nine methods. Each line contributed equally to these averages. On 1,357 Jurkat targets, giving all models the same measurements from other lines narrowed the discrimination gap between each of five single-line models and the jointly trained model. For HCT116-only training, the gap narrowed by 93\%. We then examined the responses of individual genes in Jurkat and K562. Most observed target--readout pairs reached the effect threshold in only one line. The source-trained models recovered similar responses more often than those meeting the threshold in only one line. Together, these comparisons show how a perturbation can remain identifiable even when its effects on individual genes are difficult to predict.

\section{Results}
\label{sec:results}

\subsection{Same-target measurements narrow all five discrimination gaps in Jurkat}

\begin{figure}[!htb]
  \centering
  \includegraphics[width=\linewidth]{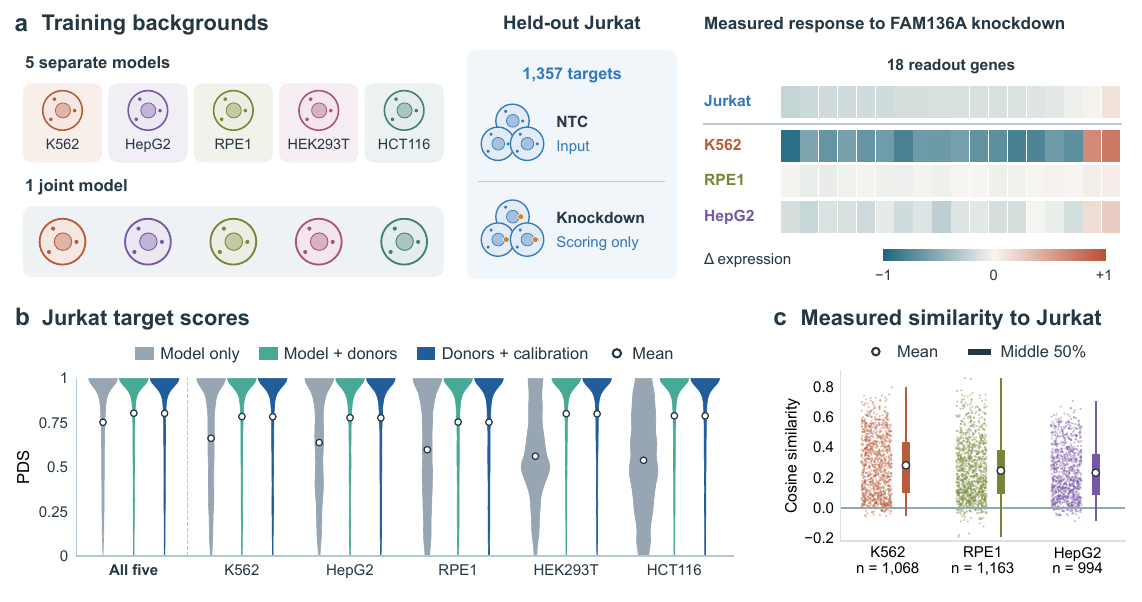}
  \caption{Same-target measurements narrow the discrimination gap in held-out Jurkat cells. (a) Five lines supplied training data separately or jointly. Jurkat controls were inputs and knockdown responses were reserved for scoring. For \textit{FAM136A}, the median-strength knockdown among 638 shared targets, the heatmap shows the 18 non-target genes with the largest mean squared response across lines. (b) PDS for 1,357 Jurkat targets, averaging seeds 42 and 7 per target. Gray shows the model alone and green adds donor profiles. The blue arm (Donors + calibration) retains the model and calibrates the blend, as in Table~\ref{tab:jurkat-pds}. Each violin is scaled to its own peak. (c) Each dot gives the cosine similarity between measured responses to the same knockdown in Jurkat and a source line across 6,642 genes. K562 data are from Replogle's essential-gene screen. Thick lines show interquartile ranges and thin lines the full range. Open circles in (b,c) mark means.}
  \label{fig:multibackground}
\end{figure}

We trained Macro separately on K562, HepG2, RPE1, HEK293T and HCT116, then trained a sixth model on all five lines. All six used unperturbed Jurkat controls at prediction time. We reserved Jurkat knockdown responses for scoring (Fig.~\ref{fig:multibackground}a). The perturbation discrimination score (PDS) measures how well the predicted profile distinguishes the correct knockdown from other candidates. We excluded the perturbed gene itself.

On 1,357 Jurkat targets, the jointly trained model scored 0.7532 and the single-line models scored 0.5395--0.6633. We then gave each model the same measured profiles for each target from other cell lines, termed donor profiles. The joint model reached 0.8042 and the single-line models reached 0.7547--0.8019. All five gaps narrowed (Fig.~\ref{fig:multibackground}b and Table~\ref{tab:jurkat-pds}).

The HCT116 model started furthest behind. Its score rose from 0.5395 to 0.7898. The gap to the joint model fell from 0.2137 to 0.0144, a 93\% reduction. Calibrating response magnitude reduced the gap slightly further to 0.0141. Scores are means over two training seeds (42 and 7) for each rank-64 Macro model.

\begin{table}[htbp]\centering\small
\caption{Perturbation discrimination in Jurkat for six rank-64 Macro models. All three settings use the same 1,357 targets. Scores are means over training seeds 42 and 7.}\label{tab:jurkat-pds}
\begin{tabular}{@{}lrrr@{}}\toprule
Training background & Model only & Model + donors & Model + donors + calibration \\ \midrule
All five & 0.7532 & 0.8042 & 0.8034 \\
K562 & 0.6633 & 0.7853 & 0.7844 \\
HepG2 & 0.6392 & 0.7788 & 0.7783 \\
RPE1 & 0.5988 & 0.7547 & 0.7538 \\
HEK293T & 0.5627 & 0.8019 & 0.8007 \\
HCT116 & 0.5395 & 0.7898 & 0.7893 \\
\bottomrule\end{tabular}\end{table}

The similarity of a donor profile to the measured Jurkat response varied widely from target to target (Fig.~\ref{fig:multibackground}c). Mean cosine similarities were 0.2834 for K562, 0.2485 for RPE1 and 0.2343 for HepG2, with overlapping distributions. Weighting donors by the similarity of non-targeting controls (NTCs) raised PDS in K562 and lowered it in both HepG2 pools. For the same K562 targets, the gain was 0.0358 with the genome-wide perturbation screen (GWPS, paired 95\% interval $[0.0280, 0.0441]$) and 0.0094 without GWPS ($[0.0031, 0.0161]$).

\subsection{A measured profile identifies the knockdown across cell lines}
\label{sec:transfer}

How much information does one measured profile carry on its own? We used the expression change measured in Jurkat as the prediction for K562, then reversed the two lines. In each direction we compared direct transfer with a version of Macro trained only on the source line and given no donor profile at prediction time.

\begin{figure}[htbp]
  \centering
  \includegraphics[width=\linewidth]{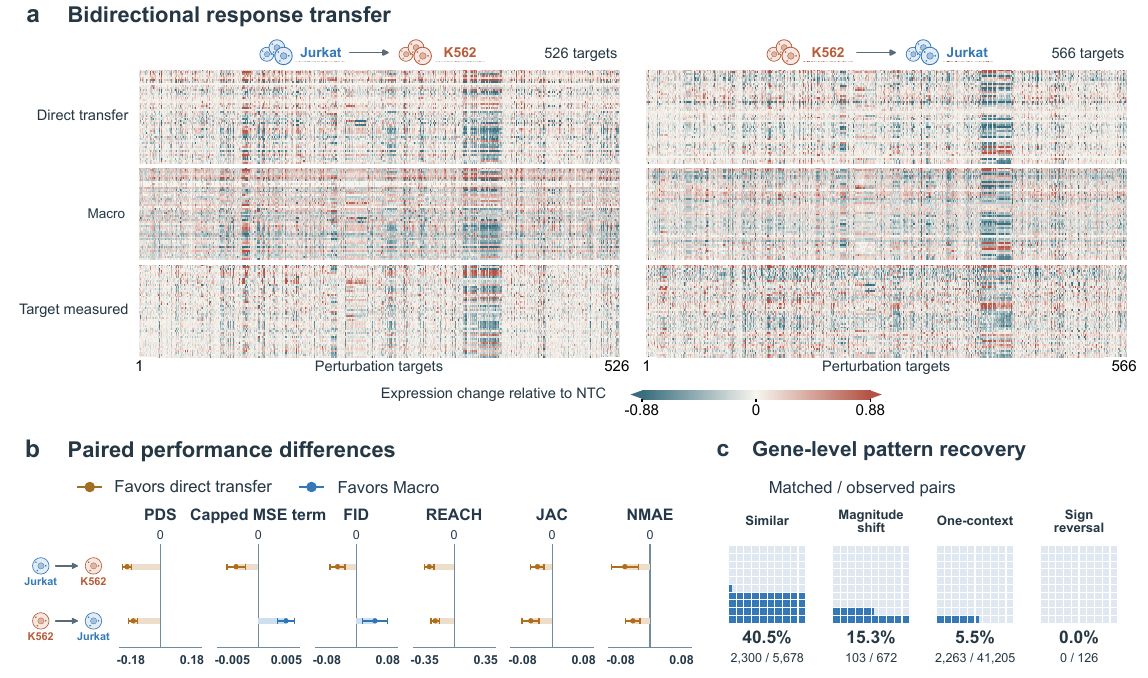}
\caption{Direct transfer better identifies the perturbation in both directions between Jurkat and K562. Macro was trained separately on each source line (seed 42) and used without donor fusion. (a) Direct transfer, model predictions and target measurements for 526 Jurkat-to-K562 targets and 566 in reverse. Colors show changes from target NTCs for the 48 readout genes with the highest mean squared measured response in each transfer direction. (b) Mean paired differences and 95\% intervals from 4,000 target bootstrap samples. Negative favors direct transfer, positive favors Macro. Capped MSE is the corrected-MSE numerator. (c) For 310 targets covered in both directions, blue shows the fraction of target--readout pairs with both response states and the cross-line pattern recovered. Counts give matched/observed pairs. See Fig.~\ref{fig:recovery} for thresholds and examples.}
  \label{fig:transfer}
\end{figure}

Direct transfer gave higher PDS in both directions (Table~\ref{tab:transfer} and Fig.~\ref{fig:transfer}a,b). The paired gain was 0.1446 from Jurkat to K562 (95\% CI $[0.1236, 0.1649]$) and 0.1175 from K562 to Jurkat ($[0.0980, 0.1383]$). In the latter direction, the model predicted the signs of expression changes more faithfully. It raised direction fidelity (FID) by 0.0362 ($[0.0123, 0.0601]$) and lowered the corrected mean squared error (MSE) numerator by 0.00332 ($[0.00227, 0.00436]$).

\begin{table}[htbp]
  \caption{Perturbation discrimination in bidirectional transfer. Each direction uses its own paired targets and candidate pool.}
  \label{tab:transfer}
  \centering\small
  \begin{tabular*}{\linewidth}{@{\extracolsep{\fill}}lrrr@{}}
    \toprule
    Direction & Targets & Direct transfer & Source-trained model \\
    \midrule
Jurkat$\to$K562 & 526 & \textbf{0.8323} & 0.6877 \\
K562$\to$Jurkat & 566 & \textbf{0.8776} & 0.7601 \\
    \bottomrule
  \end{tabular*}
\end{table}

\subsection{Most downstream responses reached the effect threshold in only one cell line}
\label{sec:typing}

A knockdown that is easy to identify may still affect different genes in different cell lines. We therefore examined the same downstream gene after the same knockdown in Jurkat and K562. The similarity analysis in Fig.~\ref{fig:multibackground}c compared 1,068 pairs of whole response profiles. Here, the unit of analysis was a knockdown target paired with a downstream readout gene.

\begin{figure}[htbp]
  \centering
  \includegraphics[width=\linewidth]{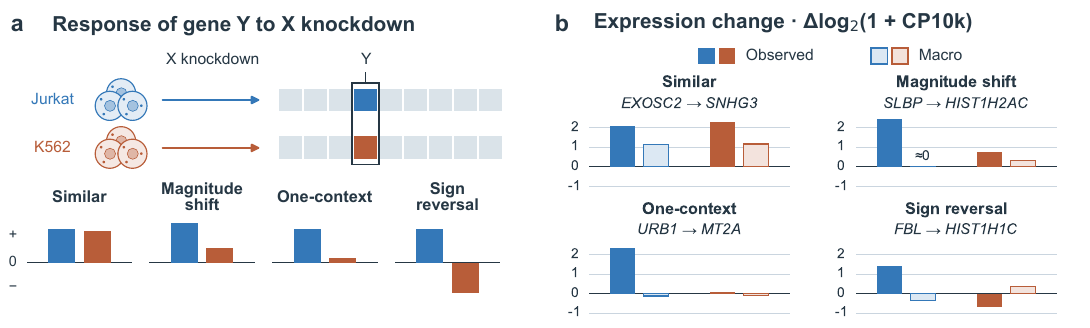}
\caption{Response patterns in Jurkat (blue) and K562 (rust). (a) After knockdown of $X$, the box marks the same readout gene $Y$ in both profiles. Bars illustrate changes from each line's non-targeting control. Of the 958 shared targets considered for Fig.~\ref{fig:transfer}c, 310 had source coverage in both directions. We scored the same donor-free rank-64 predictions as in Table~\ref{tab:typing} (seed 42), excluding $Y=X$. Recovery requires the correct pattern and state in both lines (up, down or below the $\log_2(1.25)$ threshold). For same-direction responses meeting the threshold, a gap of at least that size defines a magnitude shift. (b) Four examples selected from measurements. Solid and outlined bars show observed and predicted changes in $\log_2(1+\mathrm{CP10k})$ units, where CP10k denotes counts per 10,000 library counts (CPM divided by 100 before taking logarithms). $\approx 0$ denotes an absolute change below 0.005.}
  \label{fig:recovery}
\end{figure}

Of the 958 knockdowns shared by Jurkat and K562, 310 had source coverage in both directions. For each target--readout pair, we classified the measured change in each line as an increase, a decrease or a change below the absolute effect threshold of $\log_2(1.25)$ (Fig.~\ref{fig:recovery}a). For example, the increase in \textit{MTA2} after \textit{URB1} knockdown met this threshold in Jurkat alone (Fig.~\ref{fig:recovery}b).

Of the 47,681 pairs that reached the threshold in at least one line, \textbf{41,205 (86.4\%) reached the threshold in only one line}. Another 5,678 pairs (11.9\%) showed similar responses in both lines and 672 (1.4\%) changed in the same direction but differed in magnitude. Only 126 pairs (0.26\%) reached the threshold in both lines with opposite signs (Table~\ref{tab:typing}).

\newpage
We next evaluated the rank-64 models trained separately on each source line at seed 42 without donor profiles. Recovery required the correct response state in each line and the correct pattern across lines (Fig.~\ref{fig:transfer}c). The models recovered the shared increase in \textit{SNHG3} after \textit{EXOSC2} knockdown. After \textit{FBL} knockdown, they predicted the wrong direction of change for \textit{HIST1H1C} in both lines (Fig.~\ref{fig:recovery}b). They recovered 40.5\% of similar responses, 15.3\% of magnitude shifts, 5.5\% of responses meeting the threshold in only one line and none of the 126 reversals.

Overall, 4,666 of 47,681 pairs met the recovery criterion (9.8\%). Of the 43,015 pairs the models missed, 38,942 (90.5\%) reached the threshold in only one line. This share reflects both the prevalence of that pattern and its low recovery rate.

\begin{table}[htbp]
  \caption{Source-trained rank-64 recovery (310 bidirectionally covered targets, seed 42) by response pattern at the $\log_2(1.25)$ effect threshold. The denominator is the number of observed target--readout-gene pairs of that type.}
  \label{tab:typing}
  \centering\small
  \begin{tabular*}{\linewidth}{@{\extracolsep{\fill}}lrr@{}}
    \toprule
    Response type & Reproduced / events & Ratio \\
    \midrule
Similar response & 2,300 / 5,678 & 40.5\% \\
Amplitude change & 103 / 672 & 15.3\% \\
Single-background & 2,263 / 41,205 & 5.5\% \\
Sign reversal & 0 / 126 & 0.0\% \\
    \bottomrule
  \end{tabular*}
\end{table}

\subsection{In HepG2, direction fidelity and discrimination favor different predictors}

\begin{figure}[htbp]\centering
\makebox[.025\linewidth][l]{\raisebox{-1.1ex}{\sffamily\bfseries a}}\raisebox{\dimexpr-\height+1ex}{\includegraphics[width=.965\linewidth]{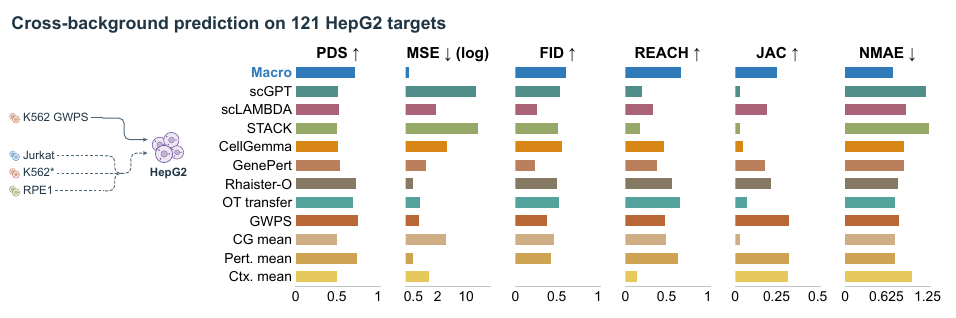}}\par
\smallskip
\makebox[.025\linewidth][l]{\raisebox{-1.1ex}{\sffamily\bfseries b}}\raisebox{\dimexpr-\height+1ex}{\includegraphics[width=.965\linewidth]{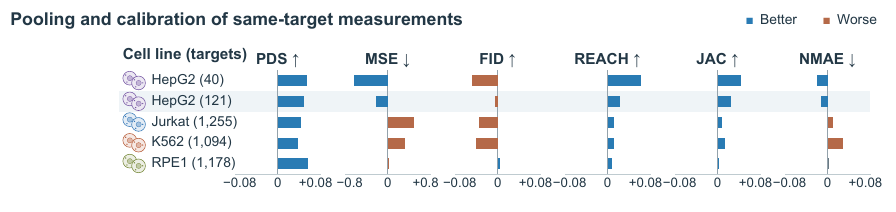}}\par
\caption{Cross-background transfer of measured same-target responses. (a) Comparison on 121 targets held out in the original HepG2 split. Macro combines information from multiple sources. K562* denotes Replogle's K562 essential-gene screen. The solid arrow shows direct transfer of the K562 GWPS response to the same knockdown in HepG2. Dashed lines show candidate sources for STACK and optimal transport (OT) transfer; each target uses sources with a measurement for that knockdown. CellGemma uses released weights. Overlap between its training data and the test measurements is unverified. CG mean denotes its historical mean response. Pert. mean averages measurements of the same knockdown across source lines. Ctx. mean averages other knockdowns within a cell line. STACK uses frozen weights. MSE uses a log axis. (b) Score changes from the base donor after donor pooling and amplitude calibration, averaged over three count-rendering seeds. Blue indicates improvement and copper indicates deterioration. MSE uses a tenfold wider axis range to accommodate its larger score changes. The second row, HepG2 (121), uses the targets in (a). The first row, HepG2 (40), uses a separate candidate pool. The K562 base donor includes same-line, same-target GWPS measurements.}\label{fig:donor-pairing}
\end{figure}

For 121 HepG2 targets, directly transferring the measured K562 GWPS response gave the highest PDS (0.7537 versus 0.7154 for multi-source Macro). Macro had higher direction fidelity (0.6163 versus 0.3884) and lower corrected MSE (0.3998 versus 0.6795) (Fig.~\ref{fig:donor-pairing}a and Table~\ref{tab:extra-transfer}). This comparison changes both the measurements available to each system and how the system uses them.

Combining additional donor responses with amplitude calibration raised PDS across all five panels. On the full HepG2 query pool the gain over the base donor was 0.0615 (paired 95\% interval $[0.0308, 0.1032]$). The increments were 0.0560 on the held-out HepG2 panel, 0.0488 on Jurkat, 0.0431 on K562 essential, and 0.0647 on RPE1 (Table~\ref{tab:donor}), with Holm-adjusted $p=0.0015$ in each case. In Jurkat and K562, FID fell and both corrected MSE and normalized mean absolute error (NMAE) rose. Fig.~\ref{fig:donor-pairing}b shows the paired donor comparison in the five pools.

\begin{table}[htbp]
  \caption{PDS gain from pooling historical responses and rescaling their amplitude, relative to the base donor. The three seeds vary only the count rendering.}
  \label{tab:donor}
  \centering\small
  \begin{tabular*}{\linewidth}{@{\extracolsep{\fill}}lr@{}}
    \toprule
    Panel & PDS increment \\
    \midrule
    HepG2 query pool & +0.0615 \\
    HepG2 held-out panel & +0.0560 \\
    Jurkat & +0.0488 \\
    K562 essential & +0.0431 \\
    RPE1 & +0.0647 \\
    \bottomrule
  \end{tabular*}
\end{table}

\subsection{Amplitude calibration improves the HepG2 composite at a fixed donor}
\label{sec:fusion-results}

For each of the 121 HepG2 targets, we fixed the pooled donor and scoring reference (Table~\ref{tab:composite}). We compared the donor with a blend of 75\% donor and 25\% rank-64 model prediction before and after amplitude calibration, without cosine gating.

The calibrated blend averaged 0.6899 on PDS across three training seeds. The PDS of 0.7154 in Fig.~\ref{fig:donor-pairing}a comes from the separate multi-source comparison.

Calibration raised the six-metric composite by 0.0398 for the donor profile (0.5452 to 0.5850) and by 0.0383 for the blend (0.5380 to 0.5763). At matched calibration, adding the model changed the composite by $-0.0087$ (paired 95\% interval $[-0.0528, 0.0339]$) and lowered PDS by 0.0500 (difference interval $[-0.0762, -0.0266]$).

Without calibration, adding the rank-64 model lowered the mean composite by 0.0072. Full Macro gained 0.0311 on the composite relative to the uncalibrated donor ($[-0.0100, 0.0702]$) and lost 0.0506 on PDS. In a separate experiment with the coupled multilayer perceptron (MLP), calibration after fusion accounted for 0.0407 of the 0.0506 net composite gain (80\%, Table~\ref{tab:oldcoupled}).

\begin{table}[t]\centering\small
\caption{Matched rank-64 comparison on 121 HepG2 targets. Columns show training seeds and their mean. Full Macro is the calibrated blend. Fusion compares the blend with the donor before calibration. Calibration and donor calibration measure the effect of rescaling each profile. Net compares full Macro with the uncalibrated donor. The final row compares the two calibrated profiles. Intervals use 20,000 paired target resamples with fixed scoring anchors and candidate pool.}\label{tab:composite}
\setlength{\tabcolsep}{2pt}
\begin{tabular*}{\linewidth}{@{\extracolsep{\fill}}lrrrr@{}}\toprule
\textbf{Composite} & 0 & 7 & 2025 & Mean\\\midrule
Donor & --- & --- & --- & 0.5452\\
Calibrated donor & 0.5993 & 0.5842 & 0.5715 & 0.5850\\
Donor + model & 0.5327 & 0.5602 & 0.5210 & 0.5380\\
Full Macro & 0.5782 & 0.5703 & 0.5804 & 0.5763\\
\midrule
\textbf{PDS} & 0 & 7 & 2025 & Mean\\\midrule
Donor & --- & --- & --- & 0.7404\\
Calibrated donor & 0.7395 & 0.7408 & 0.7393 & 0.7399\\
Donor + model & 0.6992 & 0.6759 & 0.6991 & 0.6914\\
Full Macro & 0.6971 & 0.6741 & 0.6984 & 0.6899\\
\midrule
\end{tabular*}\par
\begin{tabular*}{\linewidth}{@{\extracolsep{\fill}}lrr@{}}
95\% CI & $\Delta$ Composite & $\Delta$ PDS\\\midrule
Fusion & $[-0.0474, 0.0320]$ & $[-0.0753, -0.0257]$\\
Calibration & $[0.0103, 0.0661]$ & $[-0.0037, 0.0006]$\\
Net & $[-0.0100, 0.0702]$ & $[-0.0769, -0.0271]$\\
Donor calibration & $[0.0042, 0.0781]$ & $[-0.0037, 0.0026]$\\
Full $-$ cal. donor & $[-0.0528, 0.0339]$ & $[-0.0762, -0.0266]$\\
\bottomrule\end{tabular*}
\end{table}

After subtracting the component along the mean HepG2 validation response from observations and predictions, rank-64 fusion reduced residual expression MSE by 0.00099 (paired difference $-0.00099$, 95\% interval $[-0.00132, -0.00067]$). Calibrating the same blend increased residual MSE by 0.00160 ($[0.00136, 0.00185]$). Calibration thus improved the composite without improving every component of the expression profile. In a separate Jurkat analysis with the scale fixed in advance, calibration changed PDS by 0.000022 ($[-0.000065, 0.000112]$).

\subsection{Gene-level corrections depend on the starting profile}
\label{sec:readout-results}

In the historical configuration of Evaluation~3, we fixed the donor, gate and count generation. Panel labels informed gate selection, so these comparisons are exploratory. The per-gene correction lowered corrected MSE from 0.5242 to 0.1909 (paired 95\% interval for the change $[-0.4909, -0.2074]$, Holm-adjusted $p\approx0.0006$). Projecting the correction onto the donor direction gave 0.2453, with a difference interval spanning zero relative to the full correction. Shuffling correction vectors across targets at fixed norms raised corrected MSE to 0.8198--0.9301.

Calibration based on donor agreement raised the HepG2 composite and increased corrected MSE for the K562 donor. With donor and backbone fixed, the two HepG2 composite gains were 0.0514 and 0.0147. Shuffling the multipliers across targets erased both gains. None of the 24 per-metric paired differences reached significance after Holm adjustment. In K562, corrected MSE rose from 0.1181 to 0.2700. The K562 donor already included measurements from K562 itself. Agreement across sources did not establish that the size of the change needed rescaling in that line.

We next tested whether adjusting individual genes helped equally across starting profiles. The per-gene adjustment improved the direct output of the coupled MLP, which predicted nonzero effects for about 19\% of readout genes. Sign and amplitude replacement added 0.0355 and 0.0593 to the composite, respectively, with gains in all three training seeds. Joint replacement raised the mean from 0.3512 to 0.4556, increasing normalized JAC by 0.612 and decreasing the normalized NMAE score by 0.198. At matched mean absolute amplitude in one seed, per-gene scaling gained about 0.068 and uniform scaling lost about 0.070.

The same rule lowered the composite of donor-based predictions. The score fell from 0.5551 to 0.5084 for the three-seed donor--model fusion at unit scale. At fixed gene count, historical scores improved the ranking of significant genes. Cutting the output to far fewer genes lowered the composite.

\begin{figure}[!t]
  \centering
  \includegraphics[width=\linewidth,keepaspectratio]{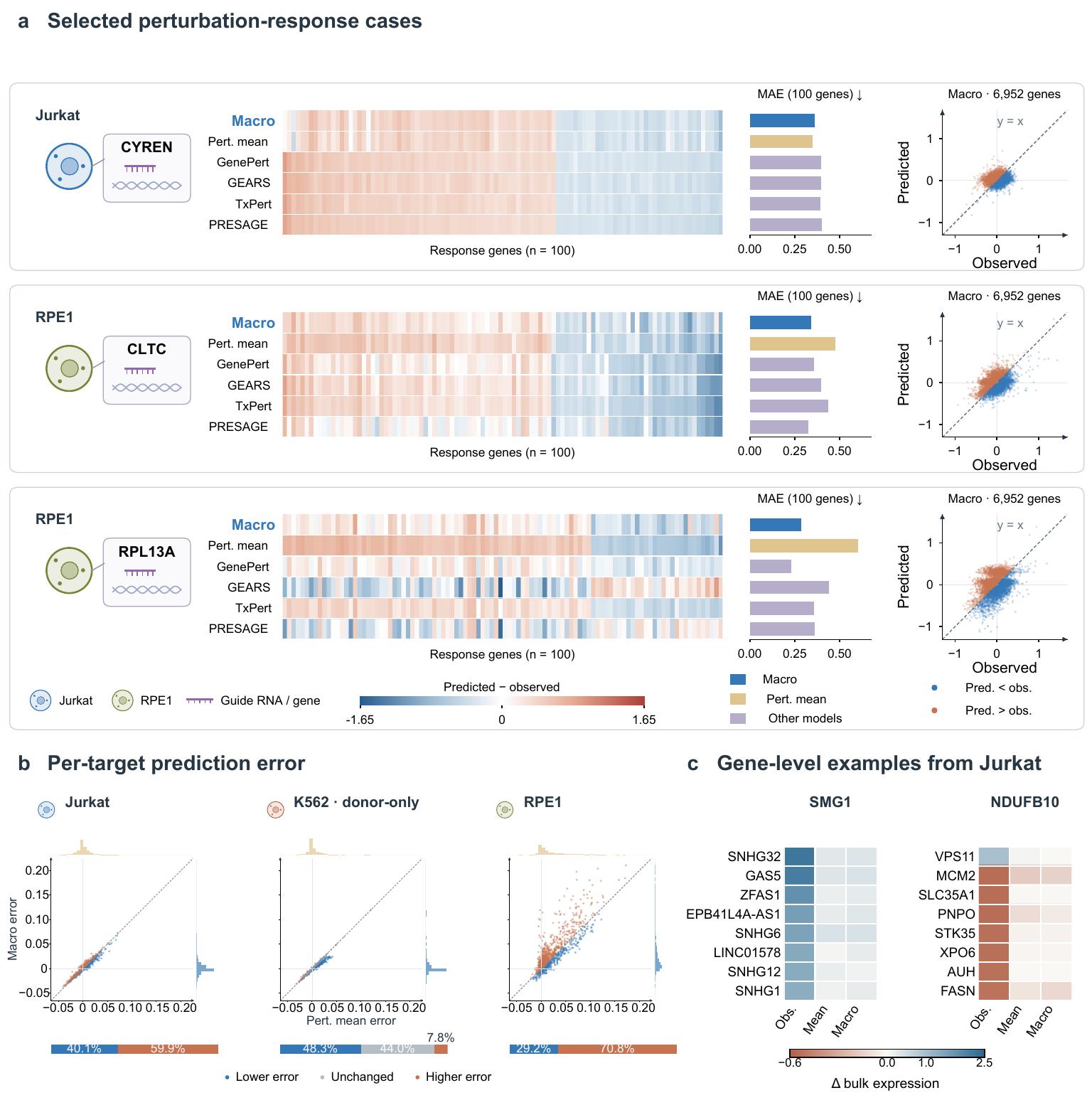}
\caption{Per-target errors and response examples from the historical systems. (a) Selected perturbations show responses and MAE on the 100 non-target genes with the strongest absolute measured changes for each example. Macro scatterplots compare predicted and observed responses on 6,952 genes after excluding the perturbed gene. (b) Each point represents a target in Jurkat (1,255), K562 (1,094), or RPE1 (1,178). Points below the diagonal have lower error for Macro than for the same-target mean. The bars summarize the percentage of targets with lower, unchanged, or higher error. (c) Each row shows one readout gene after SMG1 (left) or NDUFB10 (right) knockdown in Jurkat. Columns show the observed change in bulk expression relative to unperturbed controls, the measured same-target mean, and the Macro prediction. Both matrices use the same color scale: rust for decreases, white for zero, and blue for increases. In (b), the K562 panel uses the donor-only configuration.}
  \label{fig:target-level}
\end{figure}

Fig.~\ref{fig:target-level} gives per-target examples for the historical systems, including the K562 donor-only configuration with same-target GWPS measurements.

\subsection{Method rankings depend on which measurements are held out}

\begin{figure}[!t]\centering
\includegraphics[width=\linewidth]{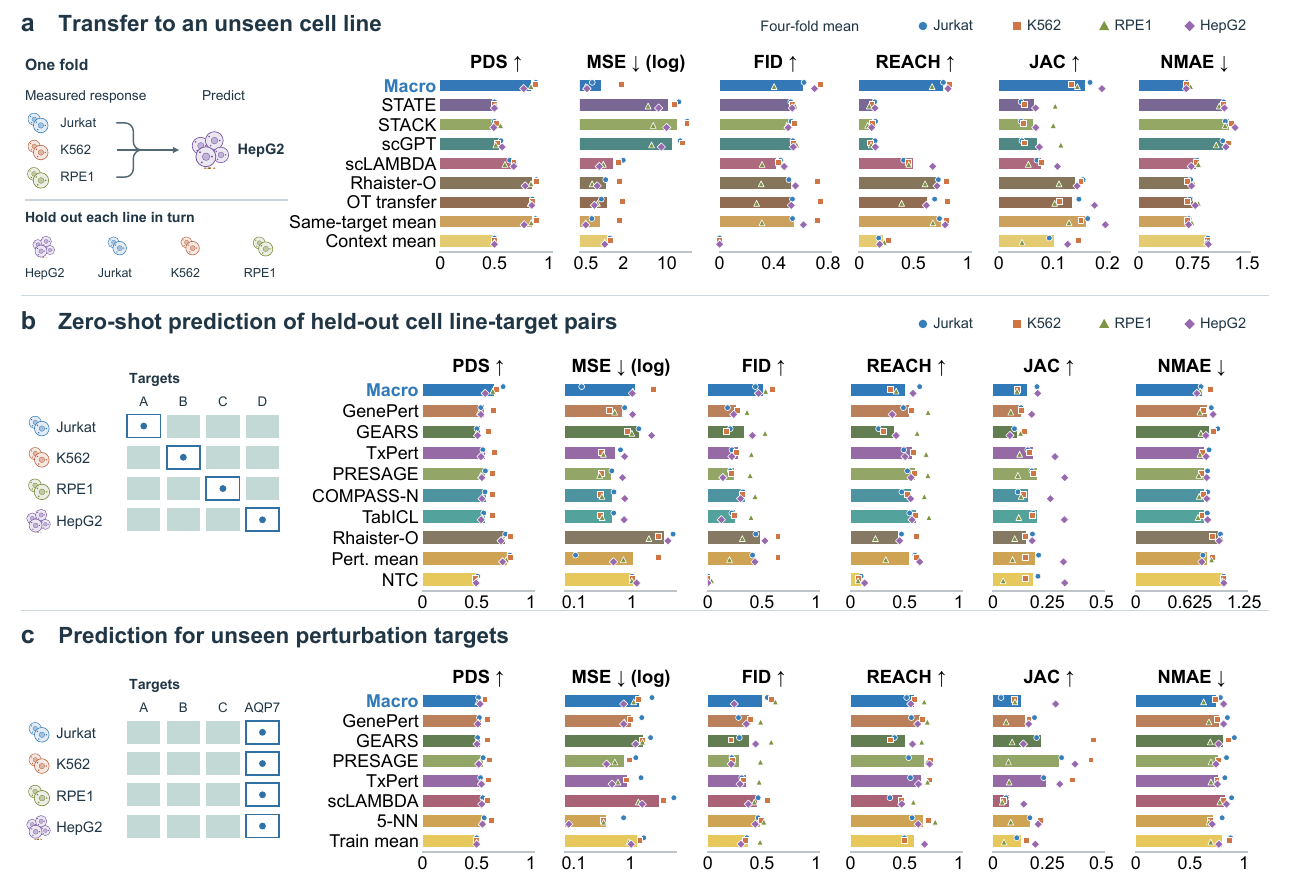}
\caption{Perturbation prediction under three holdouts. Symbols denote individual cell lines. Bars give their unweighted mean. (a) Each fold holds out one cell line, including GWPS when testing K562. HepG2, Jurkat, K562 and RPE1 contribute 867, 978, 884 and 983 targets, respectively. (b) Ten methods predict 121, 1,252, 596 and 1,175 held-out pairs in the same order. Training and retrieval exclude each test pair. Macro uses direct model predictions for HepG2 (HepG2-adapted) and K562 (Jurkat-trained), and combines model predictions with cross-line donors for Jurkat and RPE1. (c) All four lines exclude the same 128 targets from training and retrieval. Eight methods are scored on 112, 116, 108 and 113 targets, respectively, giving 449 scored line--target pairs from the 128 distinct targets. Macro combines its prediction (75\%) with the five-neighbor mean (25\%); 5-NN uses that mean alone. Panels (a,c) score 6,642 genes and (b) scores 6,953.}\label{fig:coverage}
\end{figure}

We withheld a cell line, individual line--target pairs or entire targets across all four lines (Fig.~\ref{fig:coverage}). We excluded test responses from training and retrieval but retained recipient controls. The first two designs allowed same-target measurements in other lines.

We held out each line in turn, spanning the blood-derived Jurkat and K562 lines, liver-derived HepG2 and retinal pigment epithelial RPE1 (Fig.~\ref{fig:coverage}a). Averaged equally across folds, Macro ranked first among nine methods on direction fidelity, significant-gene reach and normalized mean absolute error, second on MSE and significant-gene overlap, and fourth on perturbation discrimination. These rankings compare complete systems (Table~\ref{tab:coverage}).

Screens also leave gaps within familiar lines. A laboratory may have measured other knockdowns in K562 and target X in other cells, yet lack the response to X in K562. For Fig.~\ref{fig:coverage}b, we excluded each test pair from both training and retrieval. Macro used same-target measurements for Jurkat and RPE1 only (Table~\ref{tab:configs}). Across four equally weighted lines, Macro had the highest direction fidelity (0.5102) and lowest NMAE (0.7658). For identifying the knockdown among competing targets, the mean measured response to the same target in other lines performed best (PDS 0.7833 versus 0.6644 for Macro; Table~\ref{tab:fourbc}).

For targets with no same-target history, the question was how closely related knockdowns could approximate the missing response. One target held out in Fig.~\ref{fig:coverage}c was \textit{EEF2}, which encodes an elongation factor involved in protein synthesis~\cite{milicevic2024reading}. All four cell lines depend on this process. The prediction task is to identify which genes rise or fall in each line after \textit{EEF2} knockdown without access to any measured response to that knockdown. For this knockdown in HepG2, the five-neighbor mean gave higher direction fidelity (0.811 versus 0.735 for Macro), while Macro better identified the target (PDS 0.757 versus 0.730). Across 449 line--target pairs from 128 distinct targets, Macro had the highest four-line mean direction fidelity (0.5011 versus 0.4778 for the five-neighbor mean). Restricting each line to targets with valid FID for both methods gave an equally weighted Macro-minus-neighbor difference of $+0.0193$ (paired 95\% interval $[-0.0193, 0.0578]$). The five-neighbor mean had the lowest expression error and highest perturbation discrimination.

\subsection{A neighbor decoder reduces expression error but loses direction fidelity}
\label{sec:nohistory}

For targets held out across lines in the Nadig and Replogle essential-gene screens, we compared a learned decoder with the mean response of the same five neighbors. Across three seeds, bulk expression MSE fell by 11.4\% in Jurkat, 9.1\% in K562 and 11.2\% in RPE1. Direction fidelity also fell in all three lines. The paired 95\% intervals for the decoder minus the neighbor mean lay below zero for both metrics in every line. More accurate population averages could thus coincide with poorer predictions of the direction of change.

PDS rose by 0.0198 in K562 ($[0.0036, 0.0357]$), 0.0127 in RPE1 ($[0.0020, 0.0237]$) and 0.0044 in Jurkat ($[-0.0158, 0.0245]$). The decoder differs from the fixed blend in Fig.~\ref{fig:coverage}c.

\subsection{Within HepG2, discrimination and expression error favor different predictors}
\label{sec:supervised}

\begin{figure}[!htb]
  \centering
  \includegraphics[width=\linewidth]{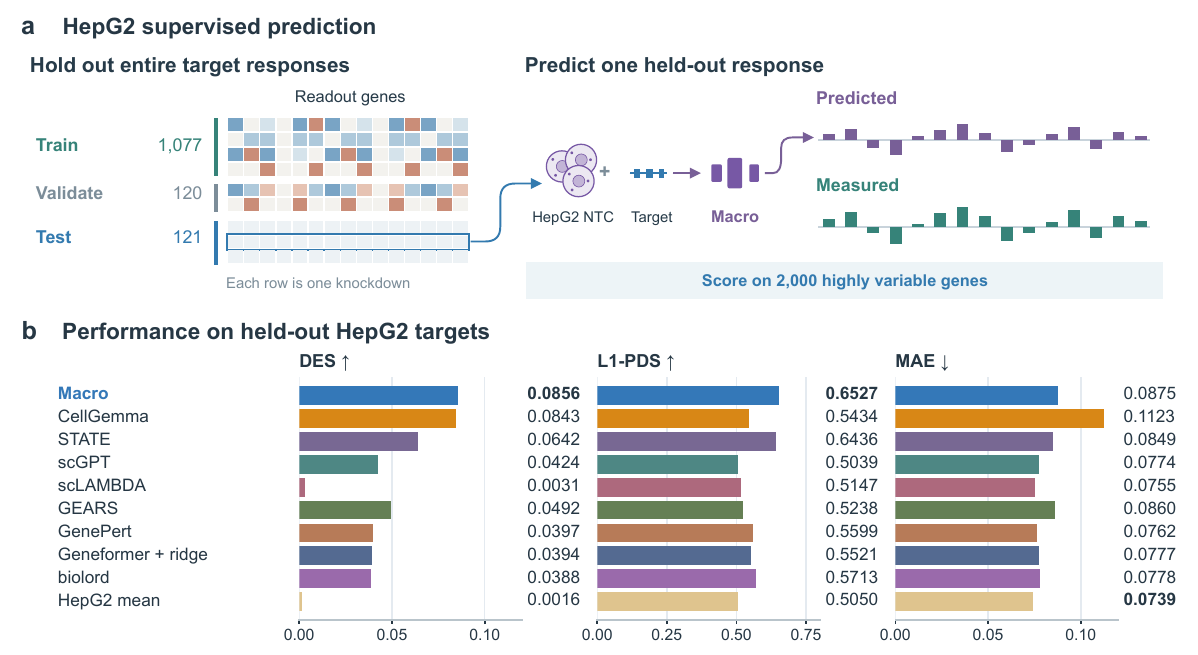}
\caption{HepG2 same-background supervision. (a) Target-level split. (b) Ten methods scored on all 121 held-out targets, 2,000 highly variable genes and 400 shared NTCs. Metrics are differential-expression overlap (DES), L1-distance perturbation discrimination (L1-PDS) and mean absolute error (MAE). Macro and STATE are shown at seed 42. Table~\ref{tab:seeds} gives scores for all three seeds and their means. CellGemma~\cite{wang2026cellgemma} uses released weights (seed 42, training overlap unknown). Other methods use seed 42 or deterministic predictions. STATE uses the control encoding for 27 out-of-vocabulary targets. scLAMBDA resolves two updated gene symbols. Macro uses the mode readout for DES and L1-PDS and the validation-selected confidence readout for MAE. Bold marks the best point estimate.}
  \label{fig:supervision}
\end{figure}

We also tested whether data from other knockdowns within HepG2 allowed a model to distinguish 121 held-out targets. We used the L1-distance version of PDS (L1-PDS), mean absolute error (MAE) and differential-expression overlap (DES). Macro had higher L1-PDS than STATE at each of the three seeds, averaging 0.6529 versus 0.6434 (Table~\ref{tab:seeds}). At seed 42, Macro ranked first (0.6527) and STATE second (0.6436) among the ten methods in Fig.~\ref{fig:supervision}b. The training mean gave the lowest MAE (0.0739). Compared with the released CellGemma model, seed-42 Macro gained 0.1093 on L1-PDS (paired 95\% interval $[0.0634, 0.1533]$) and reduced MAE by 0.0248 ($[0.0213, 0.0282]$). The DES comparison depended on the run: Macro scored 0.0856 at seed 42 and averaged 0.0805 across seeds, compared with 0.0843 for CellGemma. The seed-42 DES difference was 0.0014 before display rounding ($[-0.0167, 0.0201]$). Intervals resample targets 5,000 times within the seed-42 run.

\subsection{Few-shot transfer to KOLF gives different rankings by metric}
\label{sec:kolf}

In the KOLF2.1J induced pluripotent stem cell line (KOLF), Macro reduced population expression MSE by 0.0161 relative to BiPert-FS (95\% interval $[0.0094, 0.0267]$). The PDS difference was $+0.0581$ ($[-0.0260, 0.1433]$). BiPert-FS had higher direction fidelity on the 17 targets with valid direction scores for both methods.

\section{Discussion}
\label{sec:discussion}

\textbf{A knockdown can remain recognizable across cell lines even when different downstream genes respond.} This distinction was apparent in transfer from K562 to Jurkat. The measured K562 profile identified the knockdown more accurately, whereas the model trained on K562 predicted the direction of downstream changes more accurately. Across the two lines, most observed target--readout pairs reached the effect threshold in only one line. The source-trained models recovered just 5.5\% of these pairs. A change below the threshold may still reflect a biological response, and these frequencies depend on the cell lines and threshold examined.

\newpage
The Jurkat comparison illustrates why access to prior measurements matters even after training. Giving every model the same measured profiles from other lines narrowed all five gaps between single-line and joint training. Comparisons of virtual cells should therefore specify which measurements each model can consult at prediction time.

In HepG2, direct transfer from K562 led on discrimination and multi-source Macro scored higher on direction fidelity. This comparison changes both the sources and the predictor. With the donor fixed, amplitude calibration improved the composite for both the donor and the blend. Adding the learned response under matched calibration changed the composite by $-0.0087$ (95\% interval $[-0.0528, 0.0339]$). This comparison leaves open how much the learned prediction contributed to estimating the scale itself. Within HepG2, Macro led on discrimination at seed 42 and the training mean gave the lowest expression error (Fig.~\ref{fig:supervision}).

When no measurement of the same knockdown was available, the mean response to five related knockdowns provided a strong reference. Among targets scored by both methods, Macro achieved higher mean direction fidelity in Jurkat, K562 and RPE1. The five-neighbor mean led by 0.1779 in HepG2, consistent with the \textit{EEF2} example. The five-neighbor mean had the lowest expression error and the highest discrimination when we averaged scores across all four lines. In the separate decoder comparison, lower population expression error coincided with poorer direction fidelity in all three lines.

These results suggest two useful starting points for evaluation. For a previously screened target, compare predictions with the measured response before and after calibration. For an unscreened target, use the mean response to related knockdowns. In both settings, assess discrimination alongside the direction and magnitude of individual gene responses.

\subsection{Scope and limitations}
\label{sec:limits}

Training on one or five cell lines changes the sample size and screen composition as well as the diversity of cell backgrounds. Fig.~\ref{fig:multibackground}b measures their combined effect on transfer to Jurkat. Their individual contributions remain unresolved. The 93\% reduction describes the HCT116 comparison on this Jurkat panel, averaged over two training seeds. The reversal analysis used one seed and the two source-trained models without donor fusion.

In Evaluation~2, the K562 donor includes GWPS measurements for the same target in K562. This arm mainly measures within-line retrieval. Fig.~\ref{fig:coverage}b excludes each test pair from training and retrieval and uses the Jurkat-trained model for K562. Panel labels informed parameter selection in the historical configuration of Evaluation~3 and some sensitivity analyses. The correction and permutation results in that configuration are exploratory. The three-seed calibration and per-gene readout analyses focused on HepG2, with a separate frozen-scale check in Jurkat.

Performance also varied across screens. On the external RPE1 Multiome panel, Macro scored lower on PDS (0.5064) than both zero change (0.5321) and the donor alone (0.5833). The method comparisons cover systems we could evaluate with available implementations and checkpoints. Our conclusions about generated counts apply primarily at the population level (Section~\ref{sec:emission}).

\subsection{Implications for therapeutic target selection}
\label{sec:conclusion}

A therapeutic hypothesis may depend on reducing the expression of a specific downstream gene. If a prior screen shows a decrease but Macro predicts little change in a disease-relevant cell, that discrepancy identifies a response worth testing directly. Our experiments measure transcriptional responses to knockdown and establish neither drug activity nor patient benefit. The next question for prospective studies is whether these comparisons improve target selection.

\section{Methods}
\label{sec:method}

\begin{figure}[htbp]
  \centering
  \includegraphics[width=\linewidth]{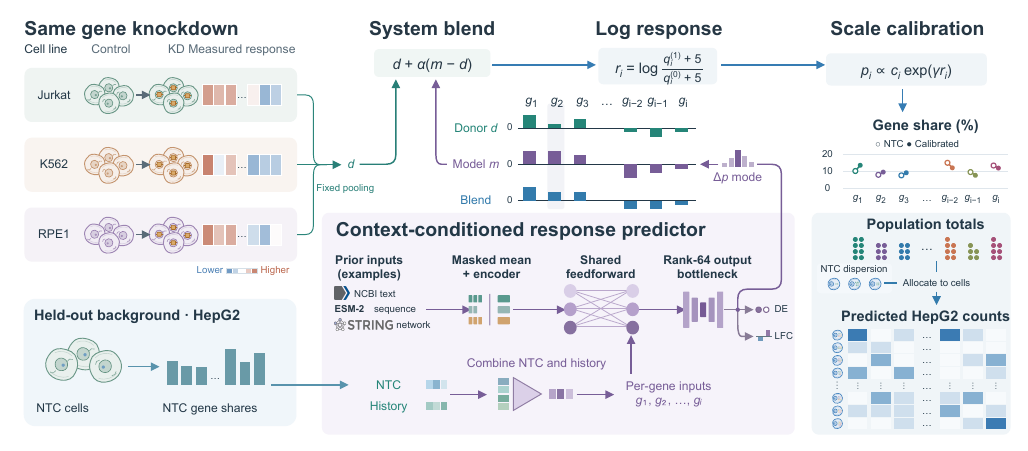}
  \caption{Macro with same-target history. Fixed pooling gives the donor $d$. The context-conditioned response predictor with a rank-64 output bottleneck estimates $m$ from the mode of the predicted $\Delta p$ distribution. Fusion and calibration produce gene totals, which are allocated to cells using the NTC dispersion. Profiles and counts are schematic.}
  \label{fig:architecture}
\end{figure}

Macro predicts the expression change after knocking down a target gene in a recipient cell line (Fig.~\ref{fig:architecture}). For a target with prior measurements, Macro pools the available profiles into a donor estimate $d_{b,t}$. A shared per-gene model predicts a full response $m_{b,t}$ using the target gene, its features and the recipient line's NTCs. We can evaluate either prediction alone or combine them with weight $\alpha$, rescale the log response by $\gamma$ and allocate gene totals across cells using the dispersion of the controls.

For a query $(b,t)$, the inputs are the recipient's non-targeting control matrix $X_b^{\mathrm{NTC}}$, the target identity $t$ and the set $\mathcal H_{b,t}$ of permitted records. Each record identifies a screen, a cell line, a knockdown and its measured effect. In Fig.~\ref{fig:coverage}b, a pair holdout excludes the tested response from training and retrieval. A line holdout removes all perturbation profiles in that line. A target holdout removes that knockdown in every line. In all three designs the recipient controls remain available. The earlier K562 retrieval experiment used a different rule (Section~\ref{sec:limits}).

\subsection{Historical response index and donor construction}
\label{sec:donor}

Seven screens across six cell lines provided approximately 10.68 million cells and 51{,}928 response conditions. \citet{replogle2022} reported K562 GWPS and the K562 and RPE1 essential-gene screens. \citet{nadig2025} reported the Jurkat and HepG2 essential-gene screens (GEO GSE264667). X-Atlas/Orion screened HCT116 and HEK293T~\citep{huang2025orion}.

The five Replogle and Nadig screens contributed 15{,}325 conditions across 9{,}867 targets. Orion contributed 36{,}603 conditions (18{,}292 targets in HCT116 and 18{,}311 in HEK293T). Each fold drew its training conditions from this corpus. The donor and differential-expression support tables covered 9{,}867 perturbations and 6{,}642 genes across four sources, namely Jurkat, K562 essential, RPE1 essential and K562 GWPS. Support counts how often a readout gene was called differentially expressed. Each training query excluded its own record by dataset, background and target. The split determined which sources were eligible.

For a query $(b,t)$, we average the permitted same-target effects using equal or fixed weights to obtain $d_{b,t}$. Applying this vector directly to the recipient controls gives the donor-only baseline. A screen can enter a mixture twice. In the historical configuration of Evaluation~3, K562 GWPS has a direct weight of 0.25 and also contributes to the four-source mean. When all four sources are present, its effective weight is $0.25+0.75/4=0.4375$.

Without a prior measurement of the same target, the five-neighbor baseline averages responses to five other knockdowns. We compare this mean with a fixed blend in Fig.~\ref{fig:coverage}c and with a learned decoder in Section~\ref{sec:nohistory}.

\subsection{Per-gene model conditioned on the target background}
\label{sec:model}

Macro uses a shared per-gene multilayer perceptron (MLP) with a rank-64 output bottleneck. The independent model pools six inputs with a masked mean. These inputs are ESM-2 protein embeddings, National Center for Biotechnology Information (NCBI) text, STRING~\citep{szklarczyk2023string}, Cancer Dependency Map (DepMap), context text, and perturbation text. An MLP maps the pooled features to a vector representing the knockdown and cell line. ESM-2 denotes the Evolutionary Scale Modeling protein language model. To estimate $m_{b,t}$, the per-gene MLP uses this vector, the gene query, control features and any permitted historical evidence. In the matched rank-64 comparison the donor is introduced after prediction (Table~\ref{tab:configs}).

The model predicts differential expression (DE), log fold change (LFC), and the expression change $\Delta p$ separately; count generation uses the center of the most probable $\Delta p$ bin. In the rank-64 checkpoint for seed 42, the grid splits $[-M,M]$ into 17 equal bins ($M=0.71858$). For zero-based bin index $k$, the decoded value is $M[2(k+0.5)/17-1]$.

In the coupled model an auxiliary loss can act on a learnable donor gate and amplitude head. The evaluation protocol fixes the fusion and calibration settings for count generation.

Same-background supervision adapts this architecture to HepG2 using three training seeds (42, 7 and 2025). A separate coupled MLP takes donor responses and differential-expression support as inputs for the three-seed fusion and calibration experiment.

\subsection{Donor fusion and amplitude calibration}
\label{sec:fusion}

The donor table covers 6,642 genes. The evaluation uses 6,642 genes for the unseen-line and unseen-target comparisons (Fig.~\ref{fig:coverage}a,c) and 6,953 for the held-out pairs and the 121-target HepG2 transfer panel. We report panel-level scores without a separate estimate for genes outside the overlap. For each gene shared by the aligned donor and model profiles, we compute
\begin{equation}
  \widehat\Delta_{b,t} = d_{b,t} + \alpha\bigl(m_{b,t}-d_{b,t}\bigr),
  \label{eq:fusion}
\end{equation}
where $b$ denotes the recipient cell line, $t$ the knockdown target, $d_{b,t}$ the pooled measured response and $m_{b,t}$ the vector of model estimates. The blended response $\widehat\Delta_{b,t}$ equals the donor at $\alpha=0$ and the model estimate at $\alpha=1$. At a common $d$ and $\alpha$, the difference between two fused vectors equals $\alpha(m_1-m_2)$ before calibration. PDS depends on ranks, so this identity alone does not determine the change in the PDS gap.

In the matched HepG2 comparison (Table~\ref{tab:composite}), we set $\alpha=0.25$ and used no gate. Only the historical configuration of Evaluation~3 used a cosine gate. If the cosine similarity between the model and donor vectors did not exceed 0.107, the system used the donor alone. We selected this threshold on the evaluation panel.

Calibration applies a common scale factor to the log response of each target. We first convert the target control and the expression after adding the predicted effect to counts per million (CPM), denoted $q_i^{(0)}$ and $q_i^{(1)}$, add a 5 CPM pseudo-count, and compute the natural-log response
\begin{equation}
  r_i=\log\frac{q_i^{(1)}+5}{q_i^{(0)}+5},
  \label{eq:response}
\end{equation}
where $i$ indexes a readout gene, $q_i^{(0)}$ and $q_i^{(1)}$ are its baseline and predicted perturbed abundances in CPM, and $r_i$ is their pseudocount-adjusted log ratio. After clipping the log response as specified for each evaluation, we compute
\begin{equation}
  p_i=\frac{c_i\exp(\gamma r_i)}{\sum_j c_j\exp(\gamma r_j)},
  \label{eq:composition}
\end{equation}
where $c_i$ and $p_i$ are the baseline and predicted fractions of counts assigned to gene $i$, $\gamma$ scales the log response, and $j$ indexes all genes in the normalization sum. The matched calibration procedure preserves the knocked-down gene, which is excluded from scoring. Allocation across cells uses target NTC dispersion.

The amplitude calibration rule computes, on the same query targets and genes, the standard deviations of the donor response $r_d$ and the fused response $r_{\mathrm{mix}}$, and sets
\begin{equation}
  \gamma_{\mathrm{hist}}=\frac{\operatorname{sd}(r_d)}{\operatorname{sd}(r_{\mathrm{mix}})},
  \label{eq:gamma}
\end{equation}
where $\operatorname{sd}$ is the standard deviation across the same target-by-gene entries in each panel and $r_d$ and $r_{\mathrm{mix}}$ are the donor and blended log responses. Each training seed yields one coefficient. Separate controls use agreement among source lines or detection counts to set target-specific multipliers.

In Table~\ref{tab:composite}, we applied the same amplitude calibration to the donor and the blend. Comparing the two calibrated profiles tests the contribution of the learned vector at matched scale. The scale estimate itself depends on the blend in Eq.~\eqref{eq:gamma}. Substituting the donor for the blend in that equation would give $\gamma=1$ for any donor with nonzero variance.

\subsection{Per-gene historical readout}
\label{sec:readout}

The per-gene historical readout is a post-processing step applied to an existing prediction. The base is the original prediction being corrected; the rule only adjusts readout genes that already have non-zero effects in the base, excluding the perturbed gene itself. The response direction prefers the sign of the historical same-target effect and, when that is unavailable, falls back, in order, to the pooled detection statistic and the model sign. Amplitude is set jointly by the historical detection statistic, the count scale at low target-NTC expression, and a floor on the historical effect. We compare sign-only, amplitude-only, and joint replacement, and test the same rule on bases with different non-zero coverage; uniform rescaling matched to the mean absolute amplitude and a rank control that fixes the number of retained genes separate per-gene adjustment from global scaling and output truncation.

\subsection{Count rendering}
\label{sec:emission}

The calibrated composition determines the allocation of counts across genes at the population level. The renderer uses a negative-binomial model with gene-specific dispersion estimated from the recipient controls to allocate counts across cells. For a fixed target and inputs, reusing the count seed reproduces the allocation. We score the resulting cell-by-gene matrix in the same way as a measured count matrix. The renderer has no separate model for cell-specific library size. Our evaluation therefore addresses population expression profiles and aggregate differential-expression calls.

\section{Evaluation design}
\label{sec:experiments}

\subsection{Data and panels}
\label{sec:panels}

Table~\ref{tab:panels} distinguishes the numbers of targets used for ranking, scoring and fitting. The original HepG2 split has 1,077 training, 120 validation and 121 test targets. Transfer on the 121 test targets uses 6,953 genes. The supervised comparison instead uses 2,000 highly variable genes (HVGs) and 400 shared NTCs. Within the 40-target query pool, 27 targets have predictions from every comparator.

In Evaluation~2, the ranking pools for Jurkat, K562 and RPE1 included validation targets. PDS ranked each query against 1,357, 1,187 and 1,281 candidates, respectively. Summary scores covered 1,255, 1,094 and 1,178 targets. The held-out pairs in Fig.~\ref{fig:coverage}b form a separate benchmark.

For direct prediction without same-target measurements, we used a 280-target HCT116 panel and a three-line panel. Intersecting an externally released list of unseen perturbations with the cross-background holdout in Jurkat, K562 and RPE1 gave 196 line--target pairs across 80 distinct targets. In the four-line unseen-target benchmark (Fig.~\ref{fig:coverage}c), 128 targets contributed 449 pairs. We weighted the four lines equally. In the paired FID comparison with the five-neighbor mean, each line contributed only targets with valid scores from both methods.

\begin{table}[htbp]
  \caption{Evaluation panels. Counts follow the order of the listed lines. Slashes separate lines, stages or subsets. The KOLF count applies to the paired direction-fidelity comparison. We used the HepG2 and Jurkat screens of \citet{nadig2025}, the K562 and RPE1 screens of \citet{replogle2022} and the Orion HCT116 screen~\citep{huang2025orion}. K562 GWPS and the K562 essential-gene screen are distinct.}
  \label{tab:panels}
  \centering\small
  \begin{tabular*}{\linewidth}{@{\extracolsep{\fill}}llr@{}}
    \toprule
    Evaluation & Background(s) & Targets or pairs \\
    \midrule
    HepG2 train / validation / test & HepG2 (Evaluation 3) & 1,077 / 120 / 121 \\
    Fig.~\ref{fig:multibackground}b, six models & Jurkat & 1,357 \\
    Fig.~\ref{fig:multibackground}c, similarity & K562, RPE1, HepG2 to Jurkat & 1,068 / 1,163 / 994 \\
    Fig.~\ref{fig:transfer}a, direct transfer & Jurkat to K562 / reverse & 526 / 566 \\
    Fig.~\ref{fig:transfer}c, pattern recovery & Shared / both directions & 958 / 310 \\
    Fig.~\ref{fig:coverage}a, unseen line & HepG2, Jurkat, K562, RPE1 & 867 / 978 / 884 / 983 \\
    Fig.~\ref{fig:coverage}b, held-out pair & Same four lines & 121 / 1,252 / 596 / 1,175 \\
    Fig.~\ref{fig:coverage}c, unseen target & Same four lines & 112 / 116 / 108 / 113 \\
    HepG2 query pool (Evaluation 1) & HepG2 & 40 (27 common) \\
    Evaluation 2, ranking pool & Jurkat, K562, RPE1 & 1,357 / 1,187 / 1,281 \\
    Evaluation 2, scored pairs & Same three lines & 1,255 / 1,094 / 1,178 \\
    Same-line supervision & HepG2 & 121 test, 2,000 HVGs \\
    No history, direct & HCT116 & 280 \\
    No history, direct & Jurkat, K562, RPE1 & 67 / 59 / 70 \\

    Few-shot comparison & KOLF & 17 jointly valid for FID \\

    \bottomrule
  \end{tabular*}
\end{table}

\newpage
\subsection{Metrics}
\label{sec:metrics}

All six metrics in the cross-background evaluations exclude the knocked-down gene. The perturbation discrimination score (PDS) measures how well a prediction identifies the correct measured response among the candidates in its pool. We interpret PDS separately for each pool. Direction fidelity (FID) scores agreement in the direction of expression changes. Significant-gene reach (REACH) measures coverage of significant genes. Jaccard overlap (JAC) measures the overlap of predicted and observed significant-gene sets. We report normalized mean absolute error (NMAE) and corrected mean squared error (MSE) as measures of expression error.

Corrected MSE deducts a sampling-error term from the direct squared error. Figure~\ref{fig:transfer}b reports the capped numerator of corrected MSE. The neighbor-decoder experiment uses bulk expression MSE and the KOLF comparison uses population expression MSE.

The HepG2 composite is $\tfrac16\sum_{k=1}^6 s_k$, where $s_k=(u_k-b_k)/(r_k-b_k)$ before clipping. For metric $k$, $u_k$ denotes the raw score. The constant-profile anchor $b_k$ assigns the same equal-weight mean over constructs in the recipient context to every query. This differs from the target-specific mean across source lines in Fig.~\ref{fig:donor-pairing}a. The reference $r_k$ averages agreement between disjoint halves of the measured cells across five splits. We clamp the normalized MSE score to $[0,1]$ and floor normalized NMAE at $-6$. The other normalized scores may lie outside $[0,1]$. Appendix~\ref{app:configs} describes how we reconstructed and checked the normalization for Table~\ref{tab:composite}.

The same-background comparison uses the 2025 Virtual Cell Challenge (VCC) profile in \texttt{cell-eval 0.6.6}, which reports differential-expression overlap (DES), L1-distance PDS, and mean absolute error (MAE) on the 121-target test set with 2{,}000 highly variable genes and 400 shared NTCs. Paired differences are reported with 95\% intervals computed by resampling targets. We apply Holm adjustment within each stated family of comparisons. The L1 distance sums absolute expression differences across genes.

\newpage
\subsection{Comparison with existing approaches}
\label{sec:related-work}

Methods for predicting perturbation responses differ in how they represent the intervention and the cell. GEARS propagates gene-graph structure~\citep{roohani2024gears}. GenePert, STATE and TabICL learn response predictors from perturbation and context inputs~\citep{chen2024genepert,adduri2026state,palla2026tabicl}, and scGPT adds an expression decoder after pretraining~\citep{cui2024scgpt}. Other approaches model basal, perturbation-specific and covariate effects or add latent states. Examples include CPA~\citep{lotfollahi2023cpa}, biolord~\citep{piran2024biolord}, COMPASS~\citep{liang2026compass}, the response decomposition model of \citet{molina2026}, BiPert~\citep{sharma2026bipert} and VCLMU~\citep{miao2026vclmu}.

Geneformer uses in silico deletion to measure embedding shifts~\citep{theodoris2023geneformer}. The scFoundation approach feeds embeddings to a GEARS-style decoder~\citep{hao2024scfoundation}. Both approaches require additional training for these panels. The Geneformer comparator in Fig.~\ref{fig:supervision}b uses a ridge regression readout. Independent benchmarks have reported limited improvements from zero-shot foundation-model representations over simple baselines~\citep{ahlmann2025,wenteler2025perteval,vinas2026systema}. We included direct transfer and other simple predictors to quantify how much the available measurements explain on their own.

\subsection{Configurations and baselines}
\label{sec:configs}

Appendix Table~\ref{tab:configs} gives the available Macro run identifiers. Comparator sources include STATE~\citep{adduri2026state}, STACK~\citep{stack2026}, scGPT~\citep{cui2024scgpt}, scLAMBDA~\citep{sclambda}, TabICL~\citep{palla2026tabicl}, GEARS~\citep{roohani2024gears}, GenePert~\citep{chen2024genepert}, TxPert~\citep{txpert}, PRESAGE~\citep{presage}, COMPASS-N~\citep{liang2026compass} and GARM~\citep{garm}. GARM required Gene Ontology (GO) annotations and covered 1,239, 1,082 and 1,163 targets in the three historical backgrounds. Appendix~\ref{app:configs} identifies implementation snapshots and the Rhaister-O comparator. The measured same-target mean, context mean and zero-effect prediction provide reference points.

\setlength{\bibsep}{1pt}\renewcommand{\bibfont}{\linespread{0.94}\small}
\bibliographystyle{isoplex-report}
\bibliography{references}

\clearpage
\appendix
\begingroup
\setlength{\intextsep}{13pt plus 1pt minus 1pt}
\renewcommand{\arraystretch}{1.13}

\section{Scores across the four cell lines}
\label{sec:historical}
Tables~\ref{tab:coverage} and~\ref{tab:fourbc} give the six scores for every method shown in Fig.~\ref{fig:coverage}. Each cell line contributes equally to the mean, regardless of its number of test targets.

\begin{table}[!htbp]\centering\fontsize{10.3}{12.3}\selectfont
\caption{Unseen-cell-line prediction (Fig.~\ref{fig:coverage}a). Scores are averaged over the four held-out lines. Bold marks the best value in each column.}\label{tab:coverage}
\begin{tabular*}{\linewidth}{@{\extracolsep{\fill}}lrrrrrr@{}}\toprule
Method & PDS $\uparrow$ & MSE $\downarrow$ & FID $\uparrow$ & REACH $\uparrow$ & JAC $\uparrow$ & NMAE $\downarrow$ \\ \midrule
Macro & 0.8407 & 0.8825 & \textbf{0.6175} & \textbf{0.7732} & 0.1592 & \textbf{0.6768} \\
STATE & 0.5036 & 10.2507 & 0.5394 & 0.1241 & 0.0648 & 1.1629 \\
STACK & 0.5159 & 14.5322 & 0.5207 & 0.1165 & 0.0637 & 1.2525 \\
scGPT & 0.5429 & 12.0057 & 0.5499 & 0.1269 & 0.0694 & 1.1727 \\
scLAMBDA & 0.6481 & 1.3614 & 0.4182 & 0.4988 & 0.0776 & 0.7927 \\
Rhaister-O & \textbf{0.8481} & 1.0327 & 0.5242 & 0.7144 & 0.1404 & 0.7244 \\
OT transfer & 0.8438 & 1.0722 & 0.5200 & 0.6293 & 0.1345 & 0.7498 \\
Same-target mean & 0.8440 & \textbf{0.8296} & 0.5469 & 0.7537 & \textbf{0.1602} & 0.7020 \\
Context mean & 0.5000 & 1.1071 & 0.0003 & 0.2166 & 0.1024 & 0.9522 \\
\bottomrule\end{tabular*}\end{table}

\begin{table}[!htbp]\centering\fontsize{10.3}{12.3}\selectfont
\caption{Four-line means for Fig.~\ref{fig:coverage}b,c. Bold marks the best score in each column.}\label{tab:fourbc}
\begin{tabular*}{\linewidth}{@{\extracolsep{\fill}}lrrrrrr@{}}\toprule
Method & PDS $\uparrow$ & MSE $\downarrow$ & FID $\uparrow$ & REACH $\uparrow$ & JAC $\uparrow$ & NMAE $\downarrow$ \\
\midrule\multicolumn{7}{l}{Fig.~\ref{fig:coverage}b: held-out pairs} \\
Macro & 0.6644 & 1.1490 & \textbf{0.5102} & 0.5021 & 0.1577 & \textbf{0.7658} \\
COMPASS-N & 0.5833 & 0.4601 & 0.3469 & 0.5583 & 0.1614 & 0.7889 \\
GEARS & 0.5298 & 1.3414 & 0.3296 & 0.4000 & 0.1119 & 0.8500 \\
GenePert & 0.5638 & 0.6750 & 0.2648 & 0.5374 & 0.1297 & 0.8206 \\
NTC & 0.4994 & 1.0597 & 0.0093 & 0.0930 & 0.1828 & 1.0101 \\
PRESAGE & 0.5789 & \textbf{0.4285} & 0.2386 & 0.5987 & 0.2022 & 0.7843 \\
Rhaister-O & 0.7619 & 3.5875 & 0.4840 & 0.4410 & 0.1523 & 0.9533 \\
Same-target mean & \textbf{0.7833} & 1.0523 & 0.4241 & 0.5424 & 0.1930 & 0.8237 \\
TabICL & 0.5764 & 0.4539 & 0.2472 & \textbf{0.6089} & \textbf{0.2028} & 0.7839 \\
TxPert & 0.5775 & 0.5028 & 0.2770 & 0.5681 & 0.1841 & 0.7923 \\
\midrule\multicolumn{7}{l}{Fig.~\ref{fig:coverage}c: unseen targets} \\
Macro & 0.5342 & 1.4278 & \textbf{0.5011} & 0.5864 & 0.1304 & 0.7383 \\
5-NN & \textbf{0.5772} & \textbf{0.3763} & 0.4778 & 0.6742 & 0.1694 & \textbf{0.7164} \\
GEARS & 0.5274 & 1.7058 & 0.3827 & 0.5016 & 0.2231 & 0.8045 \\
GenePert & 0.5387 & 1.0376 & 0.3796 & 0.6384 & 0.1450 & 0.7709 \\
PRESAGE & 0.5559 & 0.7832 & 0.2878 & \textbf{0.6779} & \textbf{0.3041} & 0.7582 \\
Train mean & 0.5001 & 1.2932 & 0.3732 & 0.5906 & 0.1265 & 0.7999 \\
TxPert & 0.5555 & 0.8720 & 0.3522 & 0.6560 & 0.2450 & 0.7547 \\
scLAMBDA & 0.5642 & 3.2043 & 0.4538 & 0.4728 & 0.0726 & 0.8271 \\
\bottomrule\end{tabular*}\end{table}

\clearpage
\endgroup
\section{Configuration record}

\label{app:configs}

\begin{table}[!htp]\centering\fontsize{9.5}{11.0}\selectfont
\caption{Model versions by experiment, with run identifiers where available.}\label{tab:configs}
\setlength{\tabcolsep}{4pt}\renewcommand{\arraystretch}{1.16}
\begin{tabular}{@{}>{\raggedright\arraybackslash}p{.40\linewidth}>{\raggedright\arraybackslash}p{.26\linewidth}>{\raggedright\arraybackslash}p{.29\linewidth}@{}}
\toprule
Experiment and run & Training setup & Same-target measurements at inference\\
\midrule\multicolumn{3}{@{}l}{\textbf{Macro with a rank-64 output bottleneck}}\\[2pt]
Fig.~\ref{fig:supervision}. HepG2 supervision\newline{\footnotesize\texttt{rank64\_\allowbreak{}hepg2\_\allowbreak{}supervised}} & HepG2 adaptation, seeds 42, 7 and 2025 & None\\[6pt]
Figs.~\ref{fig:transfer} and~\ref{fig:recovery}. Bidirectional transfer\newline{\footnotesize\texttt{rank64\_\allowbreak{}source\_\allowbreak{}jurkat\_\allowbreak{}to\_\allowbreak{}k562\_\allowbreak{}s42\_\allowbreak{}261201}}\newline{\footnotesize\texttt{rank64\_\allowbreak{}source\_\allowbreak{}k562\_\allowbreak{}to\_\allowbreak{}jurkat\_\allowbreak{}s42\_\allowbreak{}261201}} & Each source line trained separately, seed 42. The Jurkat-trained model also predicts K562 in Fig.~\ref{fig:coverage}b. & None for the model. Direct transfer is a separate comparator.\\[6pt]
Fig.~\ref{fig:coverage}a. Leave one line out & Four folds; one held-out line per fold & Same-target responses from other lines; K562 GWPS excluded in the K562 fold.\\[6pt]
Fig.~\ref{fig:coverage}b. Held-out pairs & HepG2: HepG2-adapted rank-64 (as in Fig.~\ref{fig:supervision}). K562: Jurkat-only training. Jurkat and RPE1: multi-background rank-64. & HepG2 and K562: no donor fusion. Jurkat: K562 essential, K562 GWPS, RPE1. RPE1: Jurkat, K562 essential, K562 GWPS. Each donor must cover the target.\\[6pt]
Fig.~\ref{fig:coverage}c. Unseen targets & 128 targets held out across all lines & Five neighbors; no same-target measurements.\\[6pt]
Fig.~\ref{fig:target-level}. Historical comparisons\newline{\footnotesize\texttt{rank\_\allowbreak{}bottleneck\_\allowbreak{}r64\_\allowbreak{}s42}} & HepG2 fold, 14.5M parameters, step 1,200, seed 42 & Donor responses and differential expression support where available. K562 in Fig.~\ref{fig:target-level}b uses donors alone.\\[6pt]
Table~\ref{tab:composite}. Matched calibration & Step 3,000, seeds 0, 7 and 2025 & Fixed donor after prediction, $\alpha=0.25$, no gate\\[6pt]

Fig.~\ref{fig:multibackground}b. Training across cell lines & Rank-64 Macro, seeds 42 and 7 & Added only in the two donor arms\\[3pt]
\midrule\multicolumn{3}{@{}l}{\textbf{Separate model controls}}\\[2pt]
Table~\ref{tab:oldcoupled}. Fusion and calibration & Coupled MLP, 15.7M, step 3,000, seeds 0, 7 and 2025 & Donor responses and differential expression support\\[3pt]
\midrule\multicolumn{3}{@{}l}{\textbf{Archived system checks}}\\[2pt]
Independent model check\newline{\footnotesize\texttt{indep\_\allowbreak{}a\_\allowbreak{}long\_\allowbreak{}s42}} & Independent MLP, 14.5M, trained from scratch & None\\[6pt]
Evaluations 1 and 2\newline{\footnotesize\texttt{oldinput}} & 79.1M & Donor responses and differential expression support\\[6pt]
Original submission\newline{\footnotesize\texttt{ncbi\_\allowbreak{}s42}} & 79.1M & Donor responses and differential expression support\\[6pt]
Evaluation 3 and frozen correction\newline{\footnotesize\texttt{ncbi\_\allowbreak{}wmix7030}} & 79.1M, 70:30 corpus mix & Donor responses and differential expression support\\[3pt]
\bottomrule\end{tabular}
\end{table}

\clearpage

Parameter counts are read from the saved checkpoints. The main and same-background checkpoints share one architecture; the coupled mechanism arm adds the donor and support inputs. Recorded source snapshots were STACK (arc-stack 0.1.3), scLAMBDA (\texttt{a5be849}), TxPert (\texttt{08d82ee}), COMPASS (\texttt{fb4c9e1}) and GARM (\texttt{bfb96d8}). Svensson et al. introduced Rhaister-O to predict drug responses in a new cellular context from its baseline expression~\citep{svensson2026rhaister}. Our comparison uses the benchmark implementation with a source-mean fallback. For the held-out K562 pairs it used the mean of the permitted source measurements.

\begin{table}[!htp]\centering\small
\caption{Macro and STATE scores across seeds in the same-background comparison (Fig.~\ref{fig:supervision}b). Macro uses the mode readout for DES and L1-PDS and the confidence readout for MAE in every run. Means weight seeds equally.}\label{tab:seeds}
\begin{tabular}{lrrrr}\toprule Method & Seed & DES $\uparrow$ & L1-PDS $\uparrow$ & MAE $\downarrow$ \\\midrule
Macro & 42 & 0.0856 & 0.6527 & 0.0875 \\
Macro & 7 & 0.0779 & 0.6502 & 0.0877 \\
Macro & 2025 & 0.0781 & 0.6559 & 0.0896 \\
Macro & Mean & 0.0805 & 0.6529 & 0.0883 \\
STATE & 42 & 0.0642 & 0.6436 & 0.0849 \\
STATE & 7 & 0.0647 & 0.6475 & 0.0833 \\
STATE & 2025 & 0.0604 & 0.6390 & 0.0870 \\
STATE & Mean & 0.0631 & 0.6434 & 0.0851 \\
\bottomrule\end{tabular}\par\medskip

\end{table}

\section*{Additional cross-background baselines}
The frozen scGPT and scLAMBDA models exclude the 121 HepG2 targets from training and validation. They predict 6,546 shared genes and retain control shares for the other 407. scGPT adds nine target tokens with control means. scLAMBDA uses aliases and released gene embeddings. GenePert uses frozen weights with GenePT features for 118 targets and seeded fallback features for three. Table~\ref{tab:extra-transfer} gives the six metrics on the same 121 targets and 6,953 genes.
\begin{table}[!htp]\centering\small
\caption{Transfer on 121 held-out HepG2 targets (Fig.~\ref{fig:donor-pairing}a). Macro uses multiple sources. STACK uses frozen weights with same-target donor measurements. GWPS denotes the K562 genome-wide screen. The same-target mean is labeled Pert. mean in the figure. Arrows indicate the preferred direction.}\label{tab:extra-transfer}
\begin{tabular}{lrrrrrr}\toprule
Method & PDS $\uparrow$ & MSE $\downarrow$ & FID $\uparrow$ & REACH $\uparrow$ & JAC $\uparrow$ & NMAE $\downarrow$ \\\midrule
Macro & 0.7154 & 0.3998 & 0.6163 & 0.6698 & 0.2551 & 0.7205\\
scGPT & 0.5177 & 17.4454 & 0.5364 & 0.1969 & 0.0308 & 1.2261\\
scLAMBDA & 0.5291 & 1.7743 & 0.2577 & 0.3408 & 0.1951 & 0.9259\\
GenePert & 0.5399 & 1.0333 & 0.2392 & 0.3852 & 0.1784 & 0.8918\\
STACK & 0.5018 & 19.4575 & 0.5183 & 0.1817 & 0.0277 & 1.2689\\
CellGemma & 0.5194 & 3.3606 & 0.5705 & 0.4745 & 0.0494 & 0.8885\\
OT transfer & 0.7010 & 0.7100 & 0.5255 & 0.6618 & 0.0703 & 0.7505\\
K562 GWPS donor & 0.7537 & 0.6795 & 0.3884 & 0.4821 & 0.3234 & 0.8229\\
CellGemma historical mean & 0.5001 & 3.1401 & 0.4692 & 0.4944 & 0.0315 & 0.7491\\
Same-target mean & 0.7404 & 0.4818 & 0.4361 & 0.6401 & 0.3247 & 0.7620\\
Context mean & 0.4961 & 1.2156 & 0.0000 & 0.1420 & 0.3223 & 1.0174\\
Rhaister-O & 0.7369 & 0.4892 & 0.5009 & 0.5652 & 0.2146 & 0.7985\\
\bottomrule\end{tabular}\end{table}

\clearpage

\section*{Matched calibration controls}
The rank-64 and coupled controls used the same donor, 6,953 genes, model weight 0.25 for fusion and count seed 0. Calibration preserved the knocked-down gene. The rank-64 run with seed 2025 resumed from step 2,201 after a storage interruption. The original scoring bundle was access-restricted. We recovered its linear normalization from two archived scores and verified it on five other configurations. An earlier single-run comparison used a different donor reference (0.5507 before fusion, 0.5488 after fusion, 0.5628 after calibration).
\begin{table}[htbp]
  \caption{Coupled model control. Composite scores for the held-out HepG2 panel. Numbered columns denote training seeds; count rendering uses one fixed seed, and means use unrounded scores. A dash marks entries not defined per seed.}
  \label{tab:oldcoupled}
  \centering\small
  \setlength{\tabcolsep}{4pt}
  \begin{tabular*}{\linewidth}{@{\extracolsep{\fill}}lrrrr@{}}
    \toprule
    Configuration & Seed 0 & Seed 7 & Seed 2025 & Mean \\
    \midrule
    Coupled MLP, auxiliary-loss weight 0 & 0.3264 & 0.3357 & 0.3915 & 0.3512 \\
    Pure donor, unit scale & --- & --- & --- & 0.5452 \\
    Donor--model fusion, unit scale & 0.5470 & 0.5450 & 0.5733 & 0.5551 \\
    Donor--model fusion, history scale & 0.5816 & 0.5983 & 0.6073 & 0.5958 \\
    Model output, scaled to the historical donor & 0.3350 & 0.3830 & 0.4026 & 0.3735 \\
    \bottomrule
  \end{tabular*}
\end{table}
\section{Computing resources, data and code availability}
\label{app:compute}

We used a server with eight NVIDIA A100 80\,GB GPUs. Each run used a single GPU. Training the coupled model for 3,000 steps takes about one GPU-hour. A 1,200-step run takes about 0.25 GPU-hours. Scoring one panel with the \texttt{gpudge} backend takes minutes.

The screen publications are cited in Section~\ref{sec:donor}. The implementation is recorded in the access-controlled \href{https://github.com/MedgeAI/AIVC-2026/tree/9a8a22ffba0b3aed19fd6616f699ff5530c70e92}{AIVC-2026 repository at revision \texttt{9a8a22f}}. Appendix Table~\ref{tab:configs} lists the recorded checkpoint identifiers. Access to the trained weights is by request to the authors.

\section{Evaluation controls}
\label{app:controls}

In Table~\ref{tab:composite}, the donor, recipient controls, candidate pool, count seed and scoring reference were fixed. We compared the donor and blend before and after applying the same amplitude calibration. The permutation analysis held the donor, gate and count generator fixed while changing the correction. In the historical Evaluation~3 configuration, panel labels informed gate selection. The donor-pooling comparison in Fig.~\ref{fig:donor-pairing}b changes both the sources and the scale. Per-gene controls use uniform rescaling or a matched gene count to separate magnitude and ranking effects.

We report paired 95\% intervals from target resampling within each background and apply Holm adjustment within each stated family. The seed replicates in Fig.~\ref{fig:donor-pairing}b change only count allocation. The seed replicates in Table~\ref{tab:composite} vary training with count seed 0. The target intervals do not quantify variation across cell lines.

\smallskip\noindent\begin{minipage}{\linewidth}\normalsize \textbf{Reading the notation.} $\Delta p$ labels the model's per-gene response head. $\widehat\Delta$ denotes the response after combining that output with the donor. In the results tables, $\Delta$ followed by a metric name denotes the paired score difference between the stated arms. CPM and CP10k express counts per million and per ten thousand library counts, respectively, before logarithmic transformation. DE denotes differential expression and LFC denotes log fold change.\end{minipage}

\end{document}